# Benchmarking Deep Learning and Classical Computer Vision for Mosquito Detection: Accuracy, Localization, and Computational Trade-offs

Nouman Javed[1*], Adam J. López-Denman[2^], Prasad N. Paradkar[2], Asim Bhatti[1]

**Affiliations**

[1] Deakin Institute for Intelligent Systems, Deakin University, Geelong, Victoria, 3216 Australia

[2] CSIRO Biosecurity, Australian Centre for Disease Preparedness, Geelong, Victoria 3220 Australia

^Present address: Department of Agriculture, Fisheries and Forestry, Agriculture House, Canberra, ACT 2601, Australia

**Correspondence**

*Corresponding Author(s): Nouman Javed – n.javed@deakin.edu.au

# Abstract

Automated detection of mosquitoes in laboratory videos is important for studying their movement and behavior, but selecting a suitable method requires consideration of several factors, such as detection accuracy, localization precision, and computational efficiency. We compared 23 approaches for detecting *Aedes aegypti* in controlled laboratory recordings: four YOLO models, six TorchVision detectors, and 13 classical computer-vision methods. Separate recordings provided 7,000 training images, 1,500 validation images, and 1,500 test images, with five annotated mosquitoes per image. Evaluation covered ranked detection without count information, detection at a validation-selected operating point, and localization using the known count of five mosquitoes. Performance was assessed through bounding-box accuracy, centroid localization, and CPU and GPU throughput. YOLOv8n achieved the highest mAP50–95 (0.900), with AP50 of 0.990 and GPU throughput of 65.145 frames per second. Mask R-CNN was the strongest TorchVision detector (mAP50–95 = 0.878). Median-background differencing, Laplacian-of-Gaussian detection, and adaptive Gaussian thresholding achieved AP50 values of 0.988, 0.987, and 0.986, respectively, although their performance declined more at stricter overlap thresholds. Median-background differencing achieved the highest classical operating-point F1-score (0.987), increasing to 0.990 with known-count selection, and processed 73.076 frames per second on CPU. Several classical methods also achieved mean centroid errors below one pixel for matched detections. These findings show that the advantage of the leading deep-learning models depends partly on their more precise bounding-box geometry, while classical methods remain competitive for centroid localization under controlled imaging conditions. The benchmark provides a practical basis for choosing mosquito-detection methods according to the measurements required by a behavioral experiment and the computing resources available.

# 1. Introduction

Mosquito-borne diseases remain a major public health concern worldwide, with mosquitoes transmitting pathogens that cause malaria, dengue, Zika, chikungunya, and several other infectious diseases [1]. Their distribution and the risk of disease transmission are influenced by climate, land use, urbanization, and human movement [2]. Reliable monitoring of mosquito populations and activity is therefore important for vector research and surveillance.

Mosquito behavior provides information about how vectors move, find hosts, and respond to their environment. These behaviors can be affected by pathogen infection, although the effects may vary depending on the mosquito species, pathogen, and experimental conditions [3]. Dengue infection has been associated with increased locomotor activity [4], altered locomotion and host seeking [5], and changes in flight traits [6]. Changes in neuronal activity and behavior have also been reported after Zika infection [7]. Machine learning has further been used to distinguish dengue-infected mosquitoes based on their three-dimensional flight patterns [8]. Beyond behavioral measurements, artificial intelligence has been investigated for the functional classification of neuronal spiking signals [9], including the identification of dengue and Zika infections in mosquitoes using machine learning and pretrained deep-learning models [10, 11]. Together, these studies highlight the potential of computational approaches for investigating infection-associated changes in mosquitoes, with behavioral imaging providing a means of studying their movement and activity.

Video-based methods allow mosquito movement to be studied over time without the need to manually track individual mosquitoes. Imaging and sensing methods have been developed for a range of laboratory behavioral assays [12]. Early multi-object tracking methods quantified mosquito flight activity from video recordings [13], and automated flight analysis has been used to examine capture and escape around odor-baited traps [14]. More recent systems combine convolutional neural networks with tracking, including a framework for flight monitoring [15], FlightTrackAI for flight-trajectory analysis [16], and LocoTrackAI for locomotor activity and spatial behavior [17]. These applications depend on detecting mosquito positions reliably before movement can be reconstructed.

Computer vision has also been used for a range of mosquito-related tasks beyond movement tracking, including counting different life stages and identifying mosquito characteristics. EggCountAI automated the counting of *Aedes aegypti* eggs [18], while LarvaeCountAI counted *Culex annulirostris* larvae from laboratory videos [19]. Image-based species classification has been studied using both conventional and deep-learning approaches [20]. VectorBrain extended automated identification to mosquito species, sex, and abdomen status [21]. Video-based mosquito analysis has also been extended to infection classification using hybrid vision transformer and recurrent neural network architectures [22], as well as multimodal frameworks integrating visual and textual information [23]. These applications depend on reliable mosquito detection for reconstructing movement or extracting relevant visual and behavioral features for subsequent analysis.

General-purpose animal-analysis tools offer complementary approaches to automated behavioral measurement. DeepLabCut estimates user-defined body points without physical markers [24], and SLEAP supports multi-animal pose tracking [25]. idtracker.ai maintains identities among unmarked animals [26], while TRex combines multi-animal tracking with identity and posture estimation [27]. Such systems address important stages of behavioral analysis, but selecting a detector for mosquito recordings still requires a direct comparison under the imaging conditions of a particular experiment.

Mosquito detection in cage recordings is a small-object detection problem. Individuals occupy few pixels, and motion blur or low contrast can further reduce the information available for distinguishing them from the background. A review and comparative evaluation of deep-learning detectors identified persistent challenges in small-object detection and highlighted approaches such as feature-map fusion and the use of contextual information [28]. Scale and context are also important when objects contain little spatial detail [29]. In a controlled recording environment, simple intensity or background-based methods may nevertheless provide useful detections. Comparing these methods with deep-learning detectors under the same conditions is necessary to determine when the additional computational cost is justified.

The choice of evaluation metric is particularly important for small objects. The PASCAL VOC framework established widely used bounding-box matching conventions based on Intersection over Union (IoU) [30], while COCO provides a large-scale benchmark for object detection and instance segmentation [31]. For boxes measuring only a few tens of pixels, a small coordinate error can substantially reduce IoU even when the mosquito center is located accurately. Multi-IoU average precision and centroid-based measures therefore describe different aspects of detection performance, particularly bounding-box overlap and positional accuracy. Precision and recall at a fixed operating point provide a further practical measure of false detections and missed mosquitoes.

Prior knowledge of object count also changes the detection task. In laboratory experiments where a fixed number of mosquitoes is introduced into an enclosure, the total count is known from the experimental design. When all individuals are visible in the analyzed images, this information can guide the selection of candidate detections, making localization of the known individuals the main task. The present study uses recordings of five mosquitoes per cage, with five annotated individuals in each evaluated image, providing a practical setting for assessing this use of count information. In an unknown-count setting, the detector must determine both the number and location of objects. Reporting these settings separately allows the contribution of count information to be assessed without treating it as an intrinsic improvement in the detector.

Here, we compare 23 methods for detecting *Aedes aegypti* in laboratory recordings: four Ultralytics YOLO configurations [32, 33], six TorchVision detectors [34], and 13 classical computer-vision methods. All methods use the same recording-level training, validation, and test partitions. The analysis separates ranked detection, detection at a validation-selected operating point, and localization with a known count of five mosquitoes. We examine whether method rankings change with the required box overlap, centroid accuracy, available count information, and CPU or GPU throughput. This comparison is intended to guide detector selection for automated mosquito monitoring and related imaging tasks.

# 2. Materials and Methods

## 2.1. Study design

The benchmark compared four Ultralytics YOLO models, six TorchVision detectors, and 13 classical computer-vision methods. All methods addressed one detection class, *Aedes aegypti*; biological condition was not a prediction target. Training data were used to fit the deep-learning models and derive geometric priors. Validation data were used to select model checkpoints, algorithm parameters, and operating points. Test data were reserved for final evaluation. Three analyses were conducted: ranked detection without count information, unknown-count detection at a validation-selected operating point, and fixed-count localization using the known number of five mosquitoes per image. Separating these analyses distinguished detector performance from the benefit of experimental count information.

## 2.2. Mosquito rearing, experimental setup, and image acquisition

The source recordings were generated from controlled *Aedes aegypti* behavioral experiments conducted in the insectary facilities of the CSIRO Australian Centre for Disease Preparedness (ACDP), Geelong, Australia. Mosquitoes were maintained at 27 °C and 70% relative humidity under a 12-h light/12-h dark cycle, and adults had ad libitum access to a 10% sucrose solution. Female mosquitoes were blood-fed using chicken blood and the Hemotek artificial blood feeding system (Hemotek, United Kingdom), with fully engorged females selected for the subsequent experiments. Twelve days after blood feeding, groups of five mosquitoes were placed in custom-made rectangular plexiglass cages measuring 25 × 25 × 40 cm. A solid white plexiglass wall on the recording side provided a consistent visual background and an unobstructed view of the mosquitoes.

Video was acquired using an infrared-capable Flea3 camera (Point Grey Research, Canada) at 60 frames per second. The camera has a native resolution of 1,280 × 1,024 pixels and was configured to approximately 1,040 × 1,024 pixels to match the cage field of view and limit unnecessary background. Individual mosquitoes occupied only a small fraction of each frame. In the training annotations, the median bounding box measured 18 × 18 pixels, with mean dimensions of approximately 18.22 × 18.28 pixels and interquartile ranges of 17–19 pixels in width and 17–20 pixels in height. A typical bounding box therefore represented approximately 0.03% of the recorded image area, making localization sensitive to small coordinate errors.

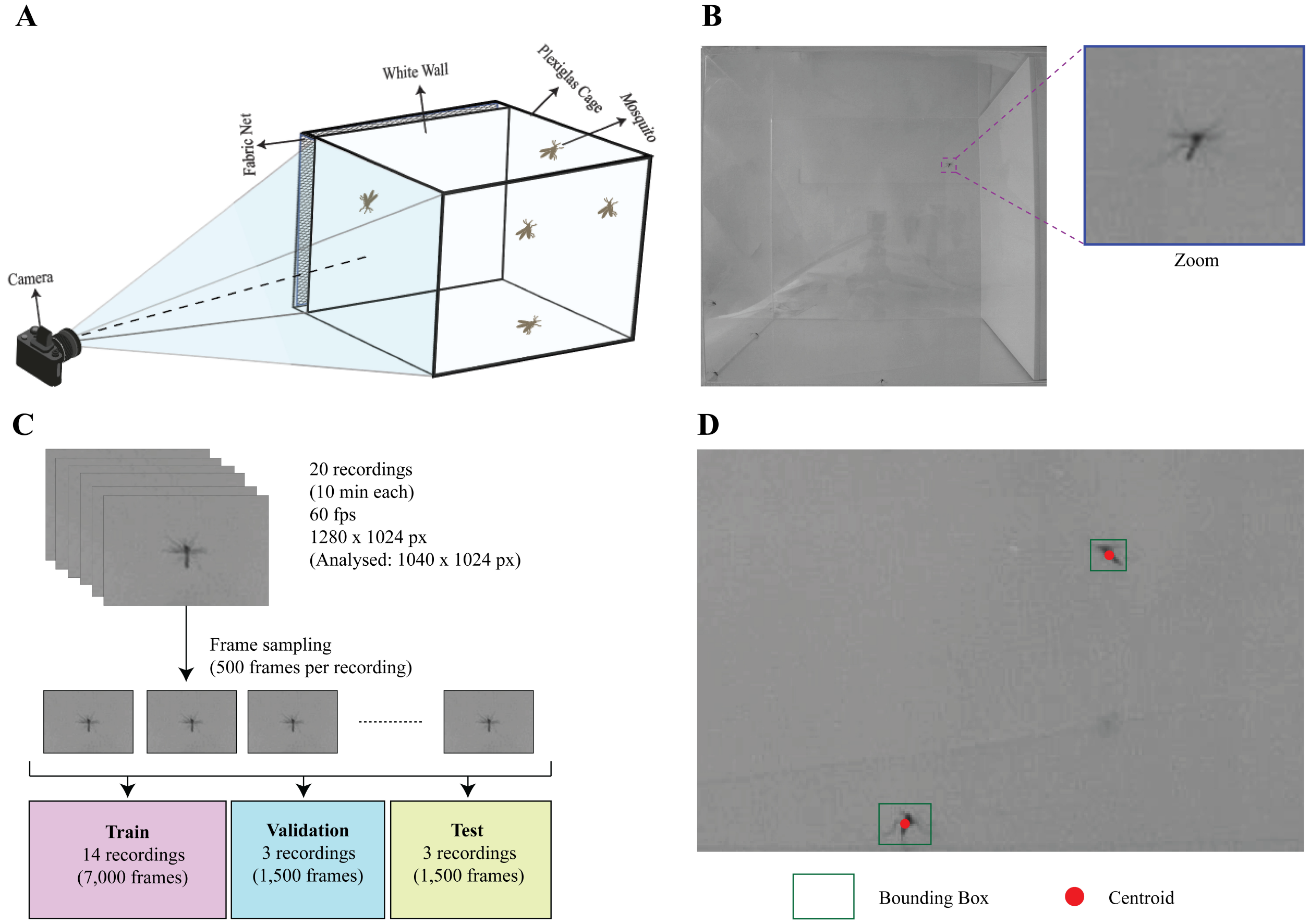

**Figure 1. Experimental setup, image acquisition, and dataset preparation.** (A) Experimental setup used for mosquito video recording, showing the plexiglass cage, white background wall, mosquito enclosure, and camera viewing direction. (B) Representative video frame and zoomed view of an individual mosquito. (C) Data acquisition and dataset preparation workflow. Twenty 10-min recordings were acquired at 60 frames per second with a native resolution of 1,280 × 1,024 pixels and analyzed at approximately 1,040 × 1,024 pixels. Five hundred frames were randomly sampled from each recording, yielding 7,000 training frames from 14 recordings, 1,500 validation frames from three recordings, and 1,500 test frames from three recordings. (D) Example mosquito annotation showing the bounding box and corresponding centroid used for detection and localization evaluation.

## 2.3. Ground-truth annotation and dataset

Video frames were manually annotated with mosquito bounding boxes in Make Sense [35] and exported in Pascal VOC XML format [30]. Twenty 10-minute recordings were allocated to training (14 recordings), validation (3 recordings), and test (3 recordings). Each recording contained 36,000 frames acquired at 60 frames per second, from which 500 frames were randomly sampled across the recording.

The resulting dataset contained 7,000 training images with 35,000 annotated bounding boxes, 1,500 validation images with 7,500 boxes, and 1,500 test images with 7,500 boxes. Each partition comprised separate recordings of different mosquito cohorts. Splitting by recording prevented frames from the same recording from appearing in both development and test data. All final detection and localization results were calculated on the 1,500 test images.

### 2.3.1. Validation-based model and parameter selection

All 1,500 validation images, containing 7,500 annotated bounding boxes, were used for model and parameter selection. Classical parameter settings were ranked primarily by validation mAP50–95, with AP50 and F1 at IoU = 0.50 used as supporting measures. Validation performance also guided deep-learning checkpoint selection and the operating-point settings used for final evaluation. These choices were fixed before test evaluation so that the reported test scores did not influence model or parameter selection. Selected configurations and training summaries are reported in Supplementary Tables S1 and S2, respectively.

## 2.4. Deep-learning detector families

The ten deep-learning detectors covered one-stage and two-stage architectures, together with compact and larger backbones. This selection allowed accuracy and computational cost to be compared across different detection strategies.

### 2.4.1. YOLO models

YOLO11n, YOLO11s, YOLOv8n, and YOLOv8s were evaluated. The YOLO approach predicts object classes and locations in a single inference pass [36]; the YOLOv8 and YOLO11 implementations are described in the Ultralytics documentation [32, 33]. Nano and small configurations were included to examine whether a larger model improved detection in this single-class task.

Each YOLO model was initialized from its corresponding pretrained weights and fine-tuned on the training images. The configured input size was 1,056 pixels, close to the acquired frame dimensions, to limit the loss of spatial detail for small mosquitoes. Training used a batch size of eight, four data-loading workers, and a maximum of 200 epochs. Early stopping used a patience of 30 epochs, and checkpoints were selected using validation performance.

### 2.4.2. TorchVision models

The TorchVision models were Faster R-CNN ResNet50-FPN-V2 and Faster R-CNN MobileNetV3-Large-FPN [37], Mask R-CNN ResNet50-FPN-V2 [38], RetinaNet ResNet50-FPN-V2 [39], SSD300-VGG16 [40], and SSDLite320-MobileNetV3-Large [41, 42]. The specific model implementations were obtained from TorchVision [34]. Faster R-CNN generates region proposals before classification and box refinement. Mask R-CNN adds an instance-mask branch, whereas RetinaNet uses dense one-stage predictions with focal loss. SSD predicts boxes at multiple feature scales, and SSDLite uses computationally efficient operations with a MobileNet backbone.

Feature pyramid networks combine information across spatial scales [43], while residual backbones support the learning of deeper image representations [44]. Including these architectures alongside compact MobileNet variants allowed the benchmark to compare localization performance with the computational demands of the feature extractor.

For Faster R-CNN, Mask R-CNN and RetinaNet, pretrained TorchVision detector weights were used and prediction heads were replaced to detect the single target class, mosquito. SSD300 and SSDLite were initialized without pretrained detector heads while retaining pretrained backbone weights where available. Because manually annotated instance masks were not available, Mask R-CNN training masks were generated as rectangular masks corresponding to the mosquito bounding boxes. Consequently, Mask R-CNN was evaluated only according to its bounding-box predictions and not as a segmentation model.

TorchVision models were trained for up to 200 epochs with an early-stopping patience of 30 epochs, retaining the checkpoint with the highest validation mAP50–95. AdamW [45] was used with weight decay of $5 \times 10^{-4}$. Learning rates were $2.5 \times 10^{-4}$ for both Faster R-CNN models and Mask R-CNN, $2 \times 10^{-4}$ for RetinaNet and SSDLite, and $1 \times 10^{-4}$ for SSD300. Gradient norms were clipped at 5.0 to limit large optimization updates. Training batch size was one for most models and two for SSDLite.

## 2.5. Classical computer-vision methods

The 13 classical methods represented intensity, morphology, local contrast, and temporal-background approaches. Single-image methods included Difference-of-Gaussian (DoG) and Laplacian-of-Gaussian (LoG) blob detection [46], maximally stable extremal regions (MSER) [47], Otsu-based dark-component detection [48], adaptive Gaussian thresholding, morphological black-hat detection, local-minimum detection, contour-based detection using Canny edges [49], and dark SimpleBlob detection [50]. These methods tested whether the contrast between mosquitoes and the cage background was sufficient for accurate localization without learned deep features.

Temporal methods comprised median-background differencing, Gaussian-mixture background subtraction (MOG2) [51], K-nearest-neighbor background subtraction [52], and frame differencing. Their inclusion assessed the usefulness of background information from a fixed camera. Each method was evaluated over a predefined parameter grid on the validation partition, using mAP50–95 as the primary selection criterion and AP50 and box F1 as supporting measures.

Classical detections were converted to bounding boxes using the method-specific box construction recorded in Supplementary Table S1. Eleven configurations used a box centered on the detected candidate with dimensions derived from the training annotations. The median training width and height were both 18 pixels, and the retained scale factor was 1.00. This fixed size provided a consistent definition of object extent where local responses or foreground components did not directly define the full mosquito box. The median represented the typical training box without undue influence from unusually large or small annotations. DoG and MSER used the patch-based box mode recorded in Supplementary Table S1.

The box-size prior was derived from training annotations, and algorithm settings were fixed after validation. Test annotations were used only to score the resulting detections. The comparison therefore evaluates the complete configured detection methods, including their box-construction rules.

## 2.6. Operating-point selection

For unknown-count operating-point evaluation, candidate score thresholds and optional post-processing settings were evaluated on the validation partition. The configuration maximizing box F1 at IoU = 0.50 was fixed before test evaluation. F1 provided a single criterion that considered both missed mosquitoes and false detections. Method-specific selection was necessary because detector scores were not directly comparable across methods. Selected settings are summarized in Supplementary Table S1.

## 2.7. Evaluation framework

### 2.7.1. Ranked detection without count information

Ranked detection was the primary analysis. Predictions were evaluated in score order, with up to 100 candidates per image and no use of the known mosquito count. PASCAL VOC and COCO provide established benchmarks for evaluating object detection [30, 31]. Average precision was calculated at IoU thresholds from 0.50 to 0.95 in steps of 0.05. The principal metric, mAP50–95, was the mean AP across these ten thresholds for the single mosquito class. AP50 described performance at the less stringent IoU = 0.50 threshold. Reporting both measures distinguished detection of the correct object region from more precise agreement with the annotated box.

### 2.7.2. Validation-selected operating-point analysis

At the validation-selected operating point, precision was calculated as TP/(TP + FP), recall as TP/(TP + FN), and F1 as 2TP/(2TP + FP + FN). TP, FP, and FN denote true-positive, false-positive, and false-negative detections, respectively. Predicted and annotated boxes were matched one to one at IoU = 0.50. Performance metrics are reported to four decimal places in the main text and tables. The abstract summarizes the tabulated values to three decimal places. The selected operating point was evaluated separately from the score-ranked AP analysis.

### 2.7.3. Secondary fixed-count localization analysis

A separate fixed-count analysis used the known experimental count of five mosquitoes per image. This count was determined by the experimental design, with five mosquitoes placed in each cage and five individuals annotated in each evaluated image. The analysis therefore assessed whether count information available in a controlled laboratory experiment could improve candidate selection and localization. Up to the five highest-scoring candidate detections were selected when available, and box precision, recall, and F1 were evaluated at IoU = 0.50 together with centroid error. Its results were reported separately from ranked detection and from the unknown-count operating point, neither of which used the count constraint.

## 2.8. Centroid localization

Centroid localization was assessed because small changes in box boundaries can markedly affect IoU for small objects. Euclidean distances between predicted and annotated box centers were used for one-to-one matching at radii from 2 to 20 pixels in 2-pixel increments. Centroid precision, recall, and F1 were reported at each radius. Mean centroid error among pairs matched within 20 pixels was the principal descriptive error measure. This mean describes matched detections; centroid precision and recall also account for false detections and missed mosquitoes. The radius sweep showed how conclusions changed as the required positional tolerance increased.

## 2.9. Computational performance

Computational performance was evaluated on an MSI laptop equipped with an Intel Core i9-13980HX processor (24 cores), 32 GB RAM, and an NVIDIA GeForce RTX 4080 Laptop GPU, running Windows 11 Pro (64-bit). Classical computer-vision methods were evaluated on CPU, while deep-learning models were evaluated on both CPU and GPU. Computational performance was reported as throughput in frames per second and mean inference time in seconds per image. These measurements reflect the performance of the tested implementations on the specified hardware rather than the processing speed of a complete video acquisition and tracking system.

## 2.10. Reproducibility and data handling

Method-specific configurations and checkpoint information are provided in Supplementary Table S1, while Supplementary Table S2 summarizes the training epochs and validation mAP50–95 values. Additional detection, localization, and computational performance results are provided in the supplementary material. The benchmarking code, selected hyperparameters, and parameter search grids are available through the associated GitHub repository (https://github.com/Nouman-

AI/MosquitoDetectionBenchmark). The trained checkpoints for all ten deep-learning models are archived on Zenodo (https://doi.org/10.5281/zenodo.24021658). The released code provides portable reference implementations of the benchmark methods. The reported experimental results were obtained using the original training and evaluation workflow, with model checkpoints and parameters selected during development and retained for final testing.

# 3. Results

## 3.1. Ranked detection performance

Final test metrics were calculated on all 1,500 held-out test images containing 7,500 annotated bounding boxes. mAP50–95 produced the clearest separation among detector families (Fig. 2A). Performance across individual IoU thresholds is provided in Supplementary Fig. S1 and Supplementary Table S3, while family-level distributions of the principal benchmark metrics are shown in Supplementary Fig. S2. YOLOv8n achieved the highest overall mAP50–95 of 0.8995, followed closely by YOLO11s at 0.8984. YOLO11n and YOLOv8s achieved 0.8907 and 0.8902, respectively. The differences among the four YOLO models were small, and increasing model size did not consistently improve detection performance. Within the YOLOv8 family, the smaller nano model achieved a slightly higher mAP50–95 than the small model, whereas the opposite pattern was observed for YOLO11.

Among TorchVision architectures, Mask R-CNN ResNet50-FPN-V2 achieved the highest mAP50–95 at 0.8778, followed by Faster R-CNN ResNet50-FPN-V2 at 0.8735 and RetinaNet ResNet50-FPN-V2 at 0.8684. Faster R-CNN with a MobileNetV3 backbone achieved 0.7716, while SSD300-VGG16 achieved 0.6821. The strongest classical method under ranked evaluation was median-background differencing, which achieved mAP50–95 = 0.6308. LoG detection followed closely at 0.6294, adaptive Gaussian thresholding achieved 0.6173, Otsu-based detection achieved 0.5886, and black-hat morphology produced 0.5031. The absolute mAP50–95 difference between YOLOv8n and the highest-ranked classical method was 0.2687, indicating a substantial advantage for learned detectors when localization was evaluated across progressively stricter IoU thresholds.

The group-level distributions in Fig. 2C show that the spread of mAP50–95 values differed across method groups. YOLO had a median mAP50–95 of 0.8946 and a narrow range of 0.8902–0.8995. The TorchVision median was 0.8200, with a range of 0.1876–0.8778, while the classical median was 0.3068, with a range of 0.0385–0.6308. These distributions describe the four, six, and thirteen evaluated configurations, respectively.

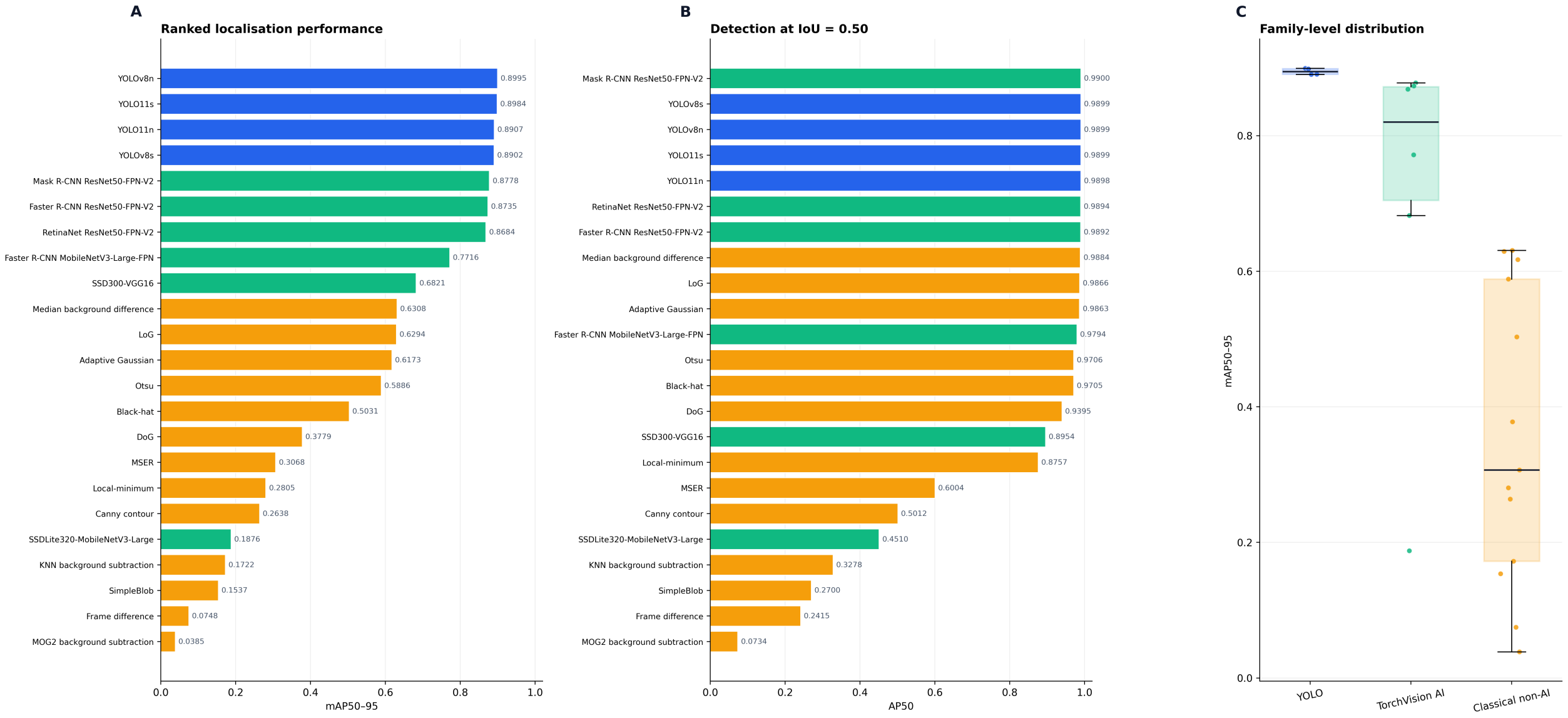

**Figure 2. Ranked detection performance across 23 methods.** (A) Mean AP across IoU thresholds from 0.50 to 0.95 (mAP50–95). (B) AP at IoU = 0.50. (C) Distributions of mAP50–95 for the four YOLO, six TorchVision, and thirteen classical configurations. Each configuration contributes one score; these distributions summarize the evaluated methods. The known mosquito count was not supplied.

## 3.2. Detection performance at IoU 0.50

A different pattern emerged at IoU = 0.50 (Fig. 2B). YOLOv8n, YOLO11s and YOLOv8s each achieved AP50 = 0.9899, while YOLO11n achieved 0.9898. Mask R-CNN achieved 0.9900, Faster R-CNN ResNet50-FPN-V2 achieved 0.9892, and RetinaNet achieved 0.9894. Several classical methods also produced very high AP50. Median-background differencing achieved 0.9884, LoG detection 0.9866, adaptive Gaussian thresholding 0.9863, Otsu-based detection 0.9706, and black-hat morphology 0.9705. Consequently, AP50 suggested much closer performance between strong classical and deep-learning detectors than mAP50–95. Median-background differencing differed from YOLOv8n by only 0.0015 in AP50 but by 0.2687 in mAP50–95. The stronger classical methods often identified the correct mosquito region, with lower agreement in box geometry as the IoU requirement increased. Reporting AP50 alone would therefore obscure an important component of the deep-learning advantage.

## 3.3. Operating-point performance of deep-learning detectors

Operating-point precision, recall and F1 after validation-controlled threshold selection are presented in Fig. 3A–C and Table 1A. YOLO11n produced the highest box F1 at IoU = 0.50, with F1 = 0.9988, precision = 0.9997 and recall = 0.9979. YOLOv8s followed with F1 = 0.9986, precision = 0.9996 and recall = 0.9976. YOLOv8n achieved F1 = 0.9983, while YOLO11s achieved F1 = 0.9978.

The strongest TorchVision models were similarly accurate at IoU50. Mask R-CNN produced precision = 0.9965, recall = 0.9985 and F1 = 0.9975, while Faster R-CNN ResNet50-FPN-V2 achieved precision = 0.9950, recall = 0.9989 and F1 = 0.9969. RetinaNet achieved F1 = 0.9938. Several architectures that differed in their reported mAP50–95 produced similarly high F1-scores when evaluated at IoU = 0.50.

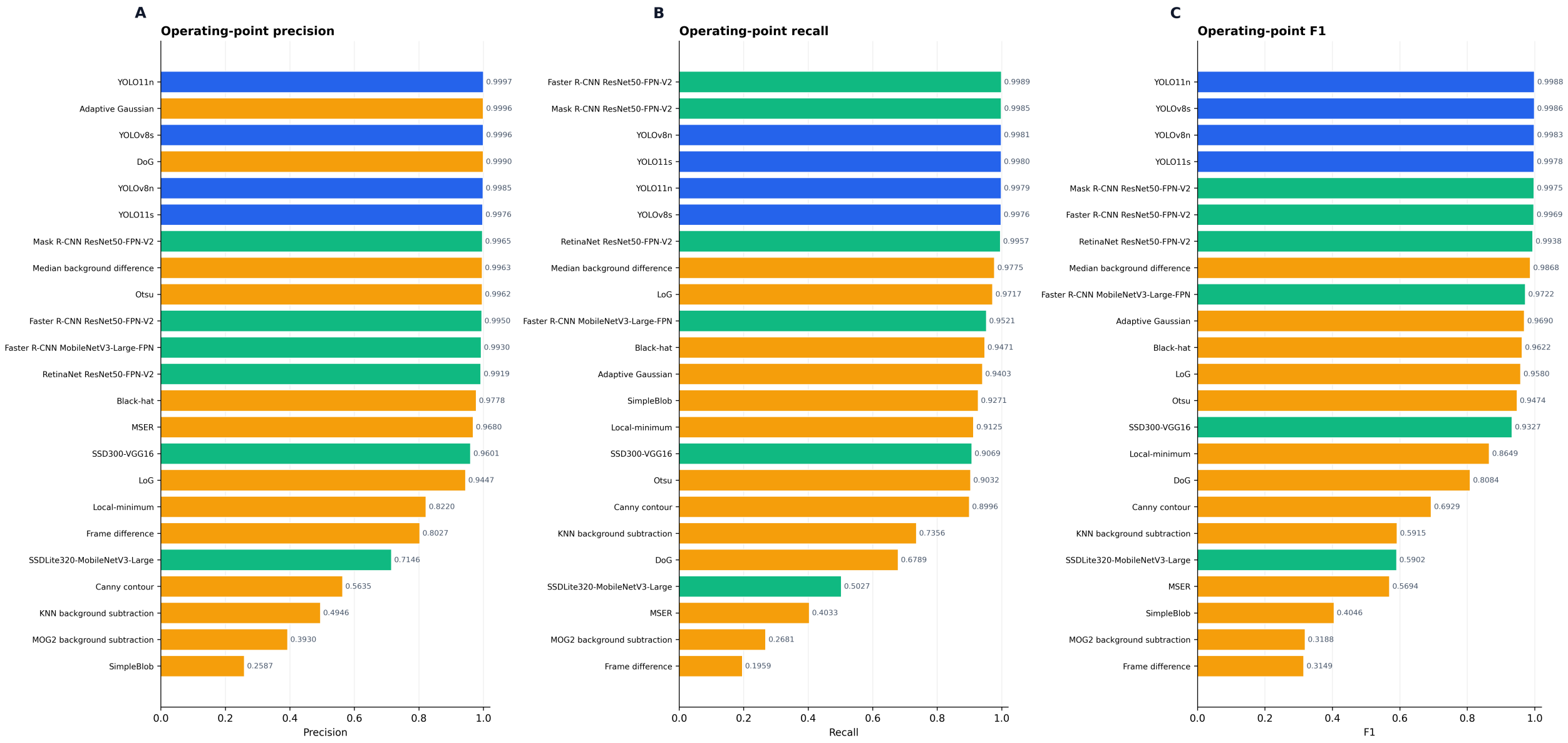

**Figure 3. Validation-selected operating-point performance.** (A) Precision, (B) recall and (C) F1-score at IoU = 0.50 after validation-based selection of confidence and post-processing settings. The selected settings were fixed before final test evaluation.

## 3.4. Precision and recall of classical methods

The classical methods showed greater variation in their error profiles. Median-background differencing achieved the highest classical operating-point F1 of 0.9868, with precision = 0.9963 and recall = 0.9775. Adaptive Gaussian thresholding achieved precision = 0.9996 and recall = 0.9403, resulting in F1 = 0.9690. Black-hat morphology achieved precision = 0.9778, recall = 0.9471 and F1 = 0.9622. LoG detection provided recall = 0.9717 at precision = 0.9447, producing F1 = 0.9580. Adaptive Gaussian thresholding achieved higher precision but lower recall than LoG, indicating different balances between false-positive and missed detections at the selected operating points.

Otsu-based detection produced F1 = 0.9474, while DoG achieved F1 = 0.8084. Several classical methods showed larger differences between precision and recall. Canny contour detection reached recall = 0.8996 but precision = 0.5635, resulting in F1 = 0.6929. SimpleBlob detection similarly produced high recall (0.9271) but low precision (0.2587), with F1 = 0.4046.

## 3.5. Centroid localization

Centroid localization helped clarify the differences observed in mAP50–95 (Fig. 4A–D). Group-specific centroid F1 curves across matching radii from 2 to 20 pixels in 2-pixel increments are provided in Supplementary Fig. S3, with the corresponding numerical results in Supplementary Table S4. Mean centroid errors were calculated over prediction–annotation pairs matched within 20 pixels at the validation-selected operating point. YOLO11s produced the lowest mean centroid error among the leading models, at 0.3504 pixels. YOLOv8s, YOLOv8n and YOLO11n produced mean errors of 0.3573, 0.3605 and 0.3648 pixels, respectively. Mask R-CNN and Faster R-CNN ResNet50-FPN-V2 achieved mean errors of 0.3758 and 0.3863 pixels, respectively.

The strongest classical detectors also achieved subpixel or approximately pixel-level centroid localization. LoG produced a mean centroid error of 0.6895 pixels, median-background differencing 0.8259 pixels, adaptive Gaussian thresholding 0.9072 pixels, and Otsu-based detection 1.0049 pixels. At the strict 2-pixel matching radius, centroid F1 remained 0.9533 for median-background differencing, 0.9428 for LoG and 0.9216 for adaptive Gaussian thresholding. Several classical methods therefore combined mean centroid errors below one pixel for matched detections with lower multi-IoU detection scores.

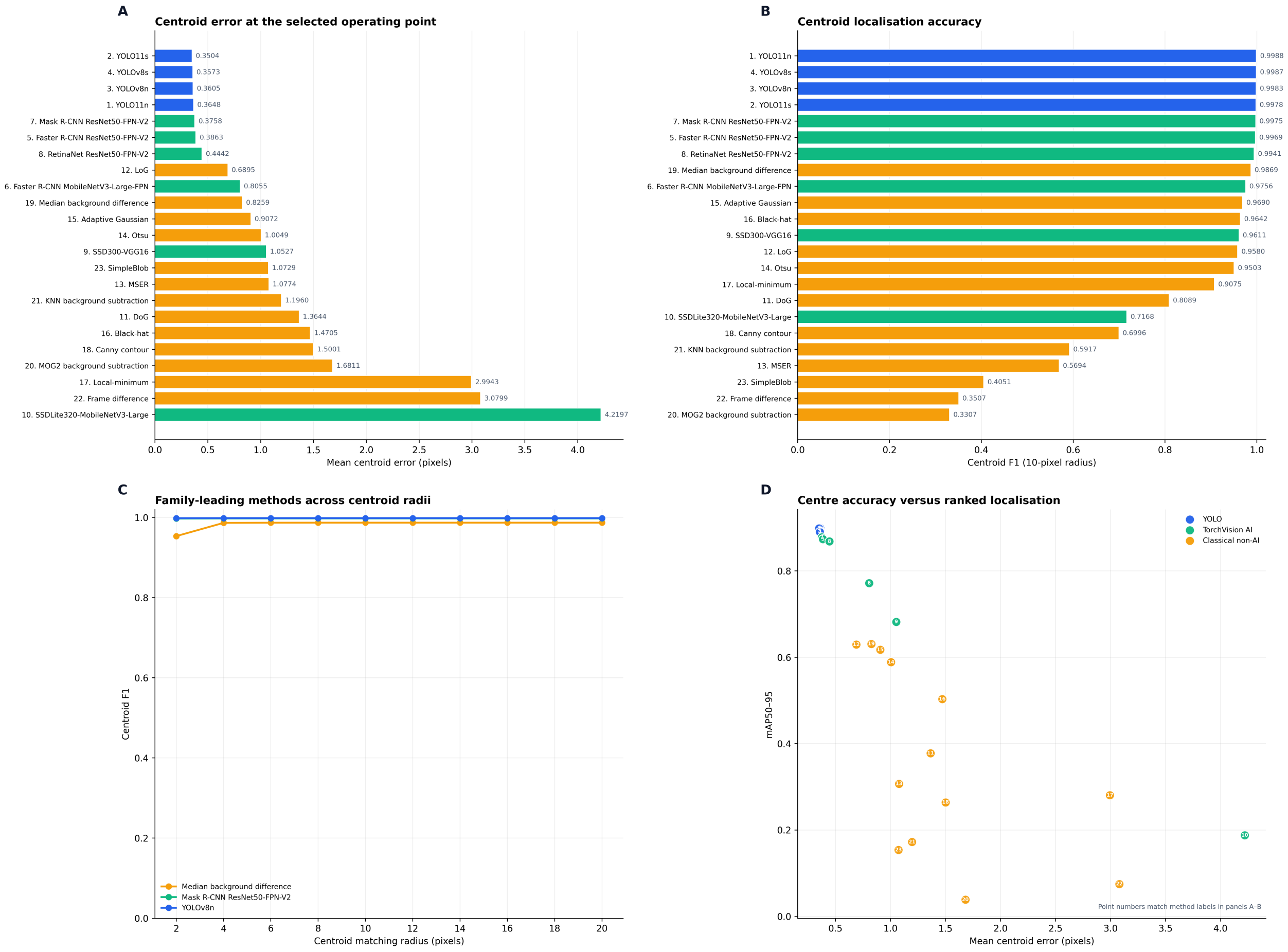

**Figure 4. Centroid localization and geometric precision.** (A) Mean centroid error at the validation-selected operating point. (B) Centroid F1 using a 10-pixel matching radius. (C) Centroid F1 across matching radii from 2 to 20 pixels in 2-pixel increments for the leading method from each detector family. (D) Relationship between mean centroid error and mAP50–95. Stable numeric identifiers are used to avoid overlapping labels in the dense scatter panel; the same identifiers are prefixed to the full method names in panels A and B.

## 3.6. Effect of known-count localization

The secondary fixed-count experiment produced a different ranking profile (Fig. 5A–C and Table 2). When up to the five highest-scoring detections were retained per image, Mask R-CNN, YOLOv8n and YOLO11n each achieved box F1 = 0.9993, while YOLO11s and YOLOv8s each achieved 0.9992. Faster R-CNN ResNet50-FPN-V2 achieved 0.9980. Among classical approaches, median-background differencing reached F1 = 0.9903, adaptive Gaussian thresholding 0.9792, LoG 0.9784, black-hat morphology 0.9733, Otsu-based detection 0.9576 and DoG 0.9388.

Differences between the unknown-count operating point and known-count selection were smaller for the leading deep-learning detectors. YOLOv8n increased from 0.9983 in unknown-count operating-point evaluation to 0.9993 under fixed-count evaluation. Several classical methods benefited more strongly: DoG increased from 0.8084 to 0.9388 and MSER from 0.5694 to 0.7127, while LoG increased from 0.9580 to 0.9784. The effect was not uniformly positive: Canny contour detection decreased from 0.6929 to 0.4809, KNN background subtraction from 0.5915 to 0.5502, and SimpleBlob detection from 0.4046 to 0.1100. Known-count selection therefore improved F1 for several methods while reducing it for others.

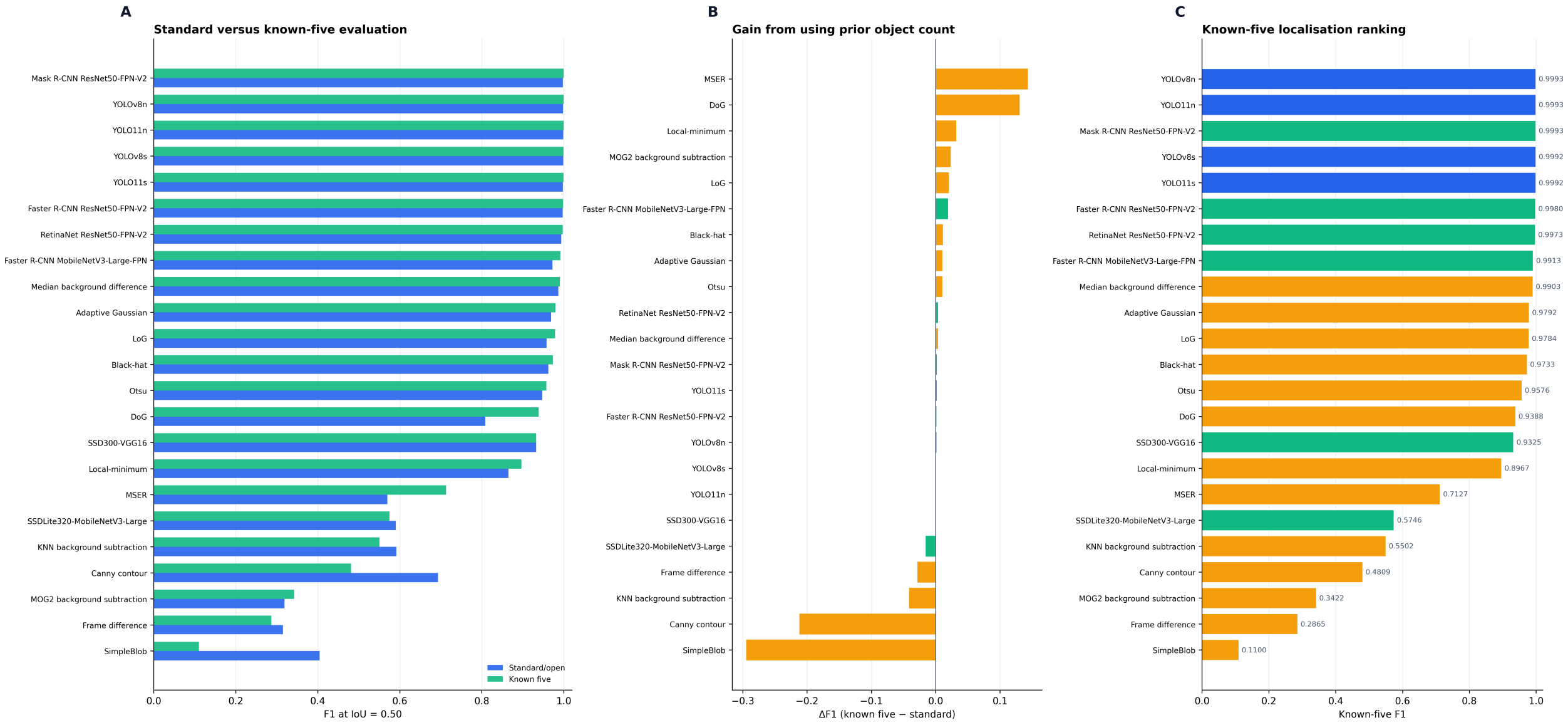

**Figure 5. Comparison of unknown-count operating-point and known-count performance.** (A) F1 at the validation-selected unknown-count operating point and under known-five selection. (B) Difference in F1, calculated as known-five F1 minus unknown-count F1. (C) Method ranking under known-five localization. Positive differences indicate higher F1 in the known-count setting.

**Table 1A.** Ranked detection and validation-selected operating-point performance on 1,500 test images containing 7,500 annotated bounding boxes. Methods are ordered by mAP50–95. Precision, recall, and F1 use IoU = 0.50; object count is not supplied in either analysis.

| Method | mAP50–95 | AP50 | Precision | Recall | F1 |
| --- | --- | --- | --- | --- | --- |
| YOLOv8n | 0.8995 | 0.9899 | 0.9985 | 0.9981 | 0.9983 |
| YOLO11s | 0.8984 | 0.9899 | 0.9976 | 0.9980 | 0.9978 |
| YOLO11n | 0.8907 | 0.9898 | 0.9997 | 0.9979 | 0.9988 |
| YOLOv8s | 0.8902 | 0.9899 | 0.9996 | 0.9976 | 0.9986 |
| Mask R-CNN ResNet50-FPN-V2 | 0.8778 | 0.9900 | 0.9965 | 0.9985 | 0.9975 |
| Faster R-CNN ResNet50-FPN-V2 | 0.8735 | 0.9892 | 0.9950 | 0.9989 | 0.9969 |
| RetinaNet ResNet50-FPN-V2 | 0.8684 | 0.9894 | 0.9919 | 0.9957 | 0.9938 |
| Faster R-CNN MobileNetV3-Large-FPN | 0.7716 | 0.9794 | 0.9930 | 0.9521 | 0.9722 |
| SSD300-VGG16 | 0.6821 | 0.8954 | 0.9601 | 0.9069 | 0.9327 |
| Median background difference | 0.6308 | 0.9884 | 0.9963 | 0.9775 | 0.9868 |
| LoG | 0.6294 | 0.9866 | 0.9447 | 0.9717 | 0.9580 |
| Adaptive Gaussian | 0.6173 | 0.9863 | 0.9996 | 0.9403 | 0.9690 |
| Otsu | 0.5886 | 0.9706 | 0.9962 | 0.9032 | 0.9474 |
| Black-hat | 0.5031 | 0.9705 | 0.9778 | 0.9471 | 0.9622 |
| DoG | 0.3779 | 0.9395 | 0.9990 | 0.6789 | 0.8084 |
| MSER | 0.3068 | 0.6004 | 0.9680 | 0.4033 | 0.5694 |
| Local-minimum | 0.2805 | 0.8757 | 0.8220 | 0.9125 | 0.8649 |

| Method | mAP50–95 | AP50 | Precision | Recall | F1 |
| --- | --- | --- | --- | --- | --- |
| Canny contour | 0.2638 | 0.5012 | 0.5635 | 0.8996 | 0.6929 |
| SSDLite320-MobileNetV3-Large | 0.1876 | 0.4510 | 0.7146 | 0.5027 | 0.5902 |
| KNN background subtraction | 0.1722 | 0.3278 | 0.4946 | 0.7356 | 0.5915 |
| SimpleBlob | 0.1537 | 0.2700 | 0.2587 | 0.9271 | 0.4046 |
| Frame difference | 0.0748 | 0.2415 | 0.8027 | 0.1959 | 0.3149 |
| MOG2 background subtraction | 0.0385 | 0.0734 | 0.3930 | 0.2681 | 0.3188 |

All values are reported to four decimal places. The two parts of Table 1 use the same method order.

**Table 1B.** Centroid localization and throughput for the same methods. Centroid error is averaged over detections matched within 20 pixels at the validation-selected operating point. Throughput values are retained from the computational benchmark.

| Method | Centroid error (pixels) | CPU (frames per second) | GPU (frames per second) |
| --- | --- | --- | --- |
| YOLOv8n | 0.3605 | 12.1852 | 65.1454 |
| YOLO11s | 0.3504 | 6.1399 | 63.1533 |
| YOLO11n | 0.3648 | 11.9337 | 60.5572 |
| YOLOv8s | 0.3573 | 6.1302 | 65.2441 |
| Mask R-CNN ResNet50-FPN-V2 | 0.3758 | 1.3796 | 21.0795 |
| Faster R-CNN ResNet50-FPN-V2 | 0.3863 | 1.4761 | 23.2990 |
| RetinaNet ResNet50-FPN-V2 | 0.4442 | 2.8543 | 34.2605 |
| Faster R-CNN MobileNetV3-Large-FPN | 0.8055 | 13.4321 | 54.8730 |
| SSD300-VGG16 | 1.0527 | 12.1635 | 76.3780 |
| Median background difference | 0.8259 | 73.0763 | — |
| LoG | 0.6895 | 8.3603 | — |
| Adaptive Gaussian | 0.9072 | 16.7962 | — |
| Otsu | 1.0049 | 13.9285 | — |
| Black-hat | 1.4705 | 18.5534 | — |
| DoG | 1.3644 | 3.3990 | — |
| MSER | 1.0774 | 18.7526 | — |
| Local-minimum | 2.9943 | 7.3141 | — |
| Canny contour | 1.5001 | 107.0815 | — |
| SSDLite320-MobileNetV3-Large | 4.2197 | 23.2287 | 60.2901 |
| KNN background subtraction | 1.1960 | 87.2614 | — |
| SimpleBlob | 1.0729 | 41.2361 | — |
| Frame difference | 3.0799 | 19.7433 | — |
| MOG2 background subtraction | 1.6811 | 71.9478 | — |

A dash indicates that no GPU measurement was reported for that classical method.

## 3.7. Inference throughput

Inference throughput varied by more than an order of magnitude across models (Fig. 6A–C). Complete CPU and GPU timing measurements are provided in Supplementary Table S5. Among deep-learning models, SSD300-VGG16 produced the highest GPU throughput at 76.3780 frames per second but achieved mAP50–95 = 0.6821. YOLOv8s and YOLOv8n achieved 65.2441 and 65.1454 frames per second, respectively, while retaining substantially higher mAP50–95 values of 0.8902 and 0.8995. YOLO11s and YOLO11n achieved 63.1533 and 60.5572 frames per second. Among the tested deep-learning models, YOLOv8n combined the highest mAP50–95 of 0.8995 with 65.1454 frames per second on GPU. Increasing YOLO model size did not consistently improve either accuracy or throughput. The associated centroid errors and CPU and GPU throughput values are listed in Table 1B.

Two-stage ResNet50 detectors were substantially more computationally demanding. Faster R-CNN ResNet50-FPN-V2 operated at 23.2990 frames per second on GPU and 1.4761 frames per second on CPU, while Mask R-CNN operated at 21.0795 frames per second on GPU and 1.3796 frames per second on CPU. Their strong localization accuracy therefore came at a considerably higher inference cost than the YOLO models. Several classical algorithms were extremely fast on CPU. Canny contour detection reached 107.0815 frames per second, KNN background subtraction 87.2614 frames per second, median-background differencing 73.0763 frames per second and MOG2 71.9478 frames per second. These high-throughput approaches varied substantially in multi-IoU detection accuracy. Median-background differencing achieved the highest classical mAP50–95 of 0.6308 and operating-point F1 of 0.9868, together with 73.0763 frames per second on CPU.

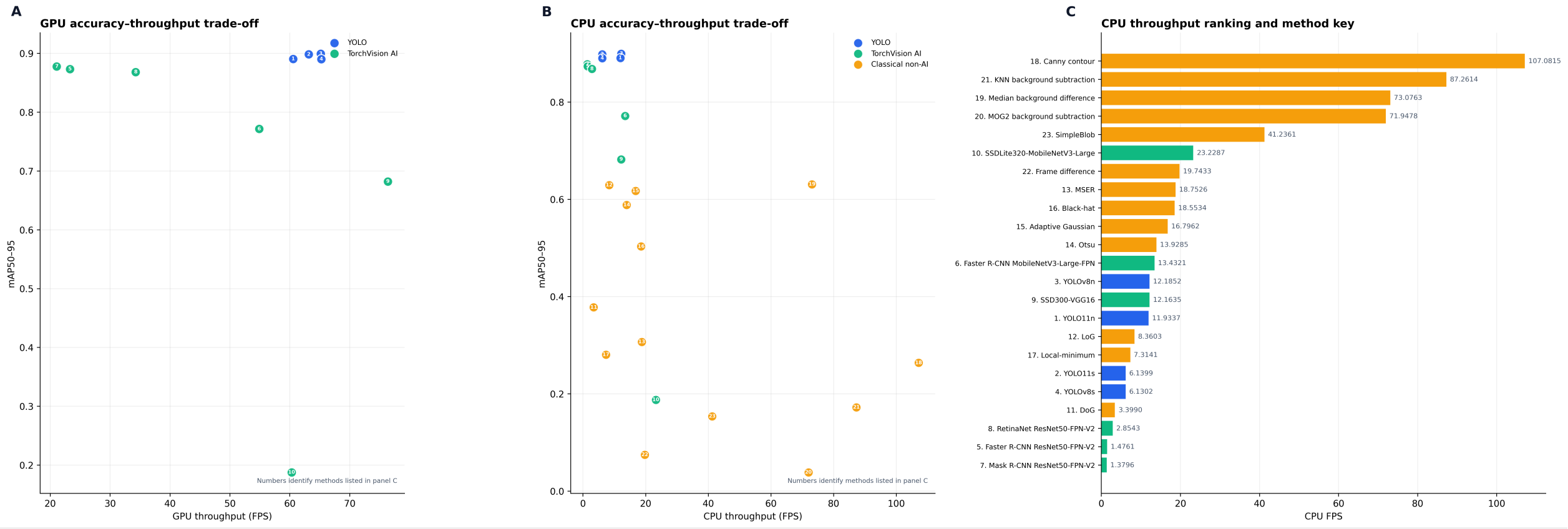

**Figure 6. Computational performance and speed–accuracy trade-offs.** (A) mAP50–95 versus GPU throughput for methods with GPU measurements. (B) mAP50–95 versus CPU throughput for methods with CPU measurements. (C) CPU throughput ranking with the complete numbered method names. The stable numeric identifiers shown inside scatter points in panels A and B correspond to the numbered method labels in panel C.

## 3.8. Validation performance and score thresholds

Validation performance differed across architectures (Fig. 7A–C). Mask R-CNN, Faster R-CNN ResNet50-FPN-V2, and RetinaNet reached their highest recorded validation mAP50–95 at epochs 114, 76, and 37, respectively (Supplementary Table S2). Their corresponding validation scores were 0.9005, 0.8990, and 0.8902, while their final test mAP50–95 values were 0.8778, 0.8735, and 0.8684. Faster R-CNN MobileNetV3 and SSD300 reached their validation maxima at epochs 110 and 112, respectively. SSDLite320 reached its validation maximum at epoch 126.

Validation-selected confidence thresholds varied across architectures. YOLO thresholds ranged from 0.70 to 0.80, while Mask R-CNN, Faster R-CNN ResNet50-FPN-V2, and SSDLite320 used 0.90. RetinaNet used 0.40, and Faster R-CNN MobileNetV3 and SSD300 used 0.05. These differences illustrate the need for method-specific operating-point selection rather than applying a common numerical confidence threshold. Supplementary Table S1 lists the selected thresholds.

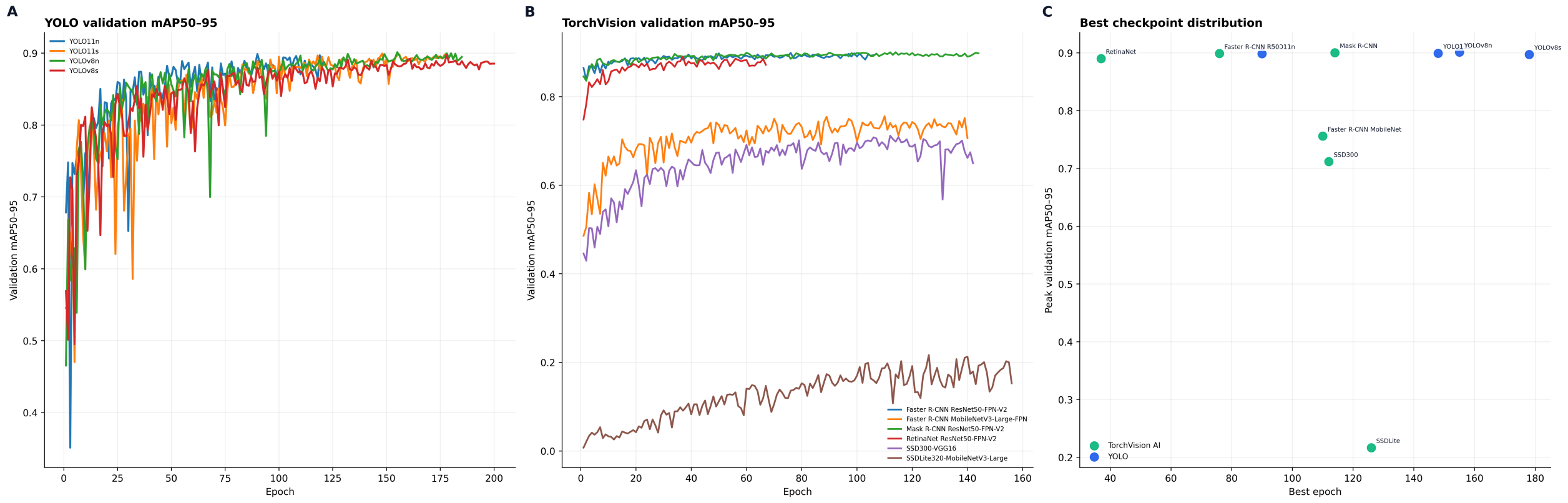

**Figure 7. Validation performance during deep-learning training.** (A) Validation mAP50–95 across epochs for the four YOLO models. (B) Validation mAP50–95 across epochs for the six TorchVision detectors. (C) Epoch and mAP50–95 at each validation-curve maximum, as summarized in Supplementary Table S2. Curve maxima are reported separately from retained checkpoint metadata in Supplementary Table S1.

**Table 2.** Known-count localization on 1,500 test images containing 7,500 annotated bounding boxes. Up to five candidate detections were selected per image. Precision, recall, and F1 use IoU = 0.50. Centroid error is the mean for matched detections.

| Method | Precision | Recall | F1 | Centroid error (pixels) |
|---|---|---|---|---|
| Mask R-CNN ResNet50-FPN-V2 | 0.9997 | 0.9989 | 0.9993 | 0.3764 |
| YOLOv8n | 0.9997 | 0.9989 | 0.9993 | 0.3610 |
| YOLO11n | 0.9997 | 0.9989 | 0.9993 | 0.3657 |
| YOLO11s | 0.9997 | 0.9987 | 0.9992 | 0.3512 |
| YOLOv8s | 0.9996 | 0.9988 | 0.9992 | 0.3577 |
| Faster R-CNN ResNet50-FPN-V2 | 0.9984 | 0.9976 | 0.9980 | 0.3862 |
| RetinaNet ResNet50-FPN-V2 | 0.9976 | 0.9969 | 0.9973 | 0.4524 |
| Faster R-CNN MobileNetV3-Large-FPN | 0.9932 | 0.9895 | 0.9913 | 0.8125 |
| Median background difference | 0.9903 | 0.9903 | 0.9903 | 0.8263 |
| Adaptive Gaussian | 0.9792 | 0.9792 | 0.9792 | 0.9100 |
| LoG | 0.9784 | 0.9784 | 0.9784 | 0.6901 |
| Black-hat | 0.9733 | 0.9733 | 0.9733 | 1.4633 |
| Otsu | 0.9576 | 0.9576 | 0.9576 | 1.0277 |
| DoG | 0.9388 | 0.9388 | 0.9388 | 1.6894 |
| SSD300-VGG16 | 0.9625 | 0.9043 | 0.9325 | 1.0507 |
| Local-minimum | 0.8967 | 0.8967 | 0.8967 | 3.0065 |

| Method | Precision | Recall | F1 | Centroid error (pixels) |
|---|---|---|---|---|
| MSER | 0.8295 | 0.6247 | 0.7127 | 1.1424 |
| SSDLite320-MobileNetV3-Large | 0.6179 | 0.5371 | 0.5746 | 4.8404 |
| KNN background subtraction | 0.6366 | 0.4844 | 0.5502 | 1.1528 |
| Canny contour | 0.4811 | 0.4807 | 0.4809 | 1.5065 |
| MOG2 background subtraction | 0.5912 | 0.2408 | 0.3422 | 1.6000 |
| Frame difference | 0.2866 | 0.2864 | 0.2865 | 4.3779 |
| SimpleBlob | 0.1100 | 0.1100 | 0.1100 | 2.8355 |

Values are rounded to four decimal places. Ties in the displayed F1 values are retained.

## 3.9. Comparison across evaluation criteria

The cross-metric comparison shows that method rankings depended on the criterion used (Fig. 8A–B). YOLO models led multi-IoU detection accuracy, while several TorchVision models also achieved high operating-point F1. Median-background differencing combined strong AP50 and known-count F1 with high CPU throughput, despite its lower mAP50–95. The summary therefore supports different choices for precise box localization and for rapid position-based analysis. Throughput ranks use the best available device for each method and should be read alongside the separate CPU and GPU comparisons in Fig. 6.

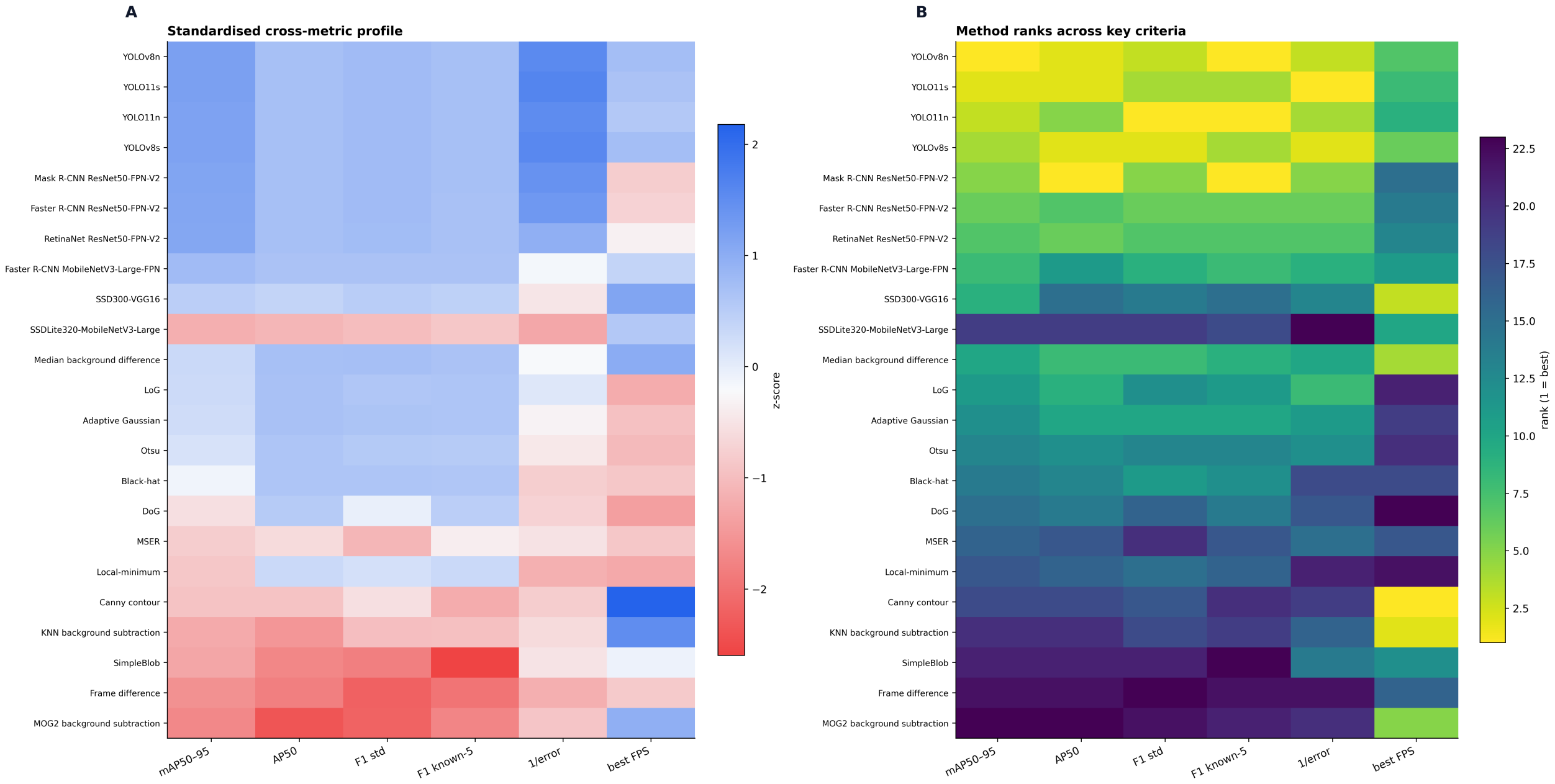

**Figure 8. Cross-metric comparison emphasizing task-dependent method selection.** (A) Standardized z-score profiles across mAP50–95, AP50, standard F1, known-five F1, inverse centroid error and best available throughput. (B) Corresponding method ranks across the same criteria, where rank 1 denotes the highest value for each criterion. The panels provide a compact overview of how detector preference changes with the metric and deployment objective. Throughput uses the fastest available measured device for each method; CPU and GPU results are shown separately in Fig. 6.

# 4. Discussion

This study compared 23 deep-learning and classical methods for detecting mosquitoes under a common evaluation framework. The main difference between the strongest methods appeared when accurate bounding-box overlap was required across multiple IoU thresholds. Several classical methods still achieved high AP50, high operating-point F1, and small centroid errors. Known-count selection improved some methods, but the benefit was not consistent across methods. These results support evaluating a detector against the requirements of the intended analysis.

YOLOv8n achieved the highest mAP50–95 of 0.8995, with a GPU throughput of 65.1454 frames per second. Within the YOLOv8 family, the nano model achieved a slightly higher mAP50–95 than the small model, whereas the opposite pattern was observed for YOLO11. These differences were relatively small, suggesting that increasing model size did not consistently improve detection performance in this controlled, single-class task. Among the evaluated models, YOLOv8n offered a favorable balance between localization accuracy and inference speed.

The two-stage TorchVision models also achieved high accuracy. Mask R-CNN and Faster R-CNN ResNet50-FPN-V2 produced mAP50–95 values of 0.8778 and 0.8735, with operating-point F1-scores of 0.9975 and 0.9969. Their GPU throughput was substantially lower than that of the YOLO models. In these results, the additional inference cost did not produce a corresponding bounding-box detection advantage over the leading YOLO configurations. This comparison concerns detection performance; it does not assess the instance-segmentation capability of Mask R-CNN.

The comparison between AP50 and mAP50–95 explains why rankings based on a single overlap threshold can be incomplete. Median-background differencing, LoG, and adaptive Gaussian thresholding achieved AP50 values of 0.9884, 0.9866, and 0.9863, close to 0.9899 for the leading YOLO methods. Their scores were lower when averaged across stricter IoU thresholds. For example, median-background differencing achieved mAP50–95 = 0.6308, compared with 0.8995 for YOLOv8n. This pattern indicates more consistent agreement with annotated box geometry among the leading deep-learning detectors.

At a median box size of $18 \times 18$ pixels, a shift of a few pixels can substantially reduce the overlap between predicted and annotated boxes. A detector can therefore estimate the mosquito center accurately while obtaining a lower score for box overlap. The centroid results support this interpretation: LoG achieved a mean error of 0.6895 pixels and median-background differencing 0.8259 pixels, despite their lower mAP50–95. These means describe matched detections and should be considered with centroid precision and recall. The use of training-derived fixed-size boxes by many classical methods also means that their overlap scores reflect both candidate localization and the suitability of the box-size prior for individual mosquitoes. These findings are consistent with the broader challenges of detecting small objects described in the detection literature [28, 29]. For position-based measurements, centroid accuracy may be more directly relevant than exact box extent.

The operating-point and known-count results further demonstrate the practical value of some classical methods. Median-background differencing achieved a validation-selected F1-score of 0.9868, increasing to 0.9903 under known-count selection, compared with 0.9993 for the leading deep-learning methods. Black-hat morphology showed a related pattern, with mAP50–95 = 0.5031 but operating-point F1 = 0.9622 and fixed-count F1 = 0.9733. These results show that some classical methods performed well at IoU = 0.50 in this controlled setting despite lower multi-IoU mAP.

The known-count comparison shows that experimental information can alter method rankings. Informative candidate scores can allow count-based selection to exclude background responses, while poor rankings can retain the wrong candidates. Candidate ranking and the availability of valid detections therefore offer possible explanations for the differences in benefit between methods. Known-count results describe a different decision rule from an unknown-count operating threshold and should be compared as a separate application setting. Studies using a known count should state how candidates are generated and selected so that improvements are not attributed solely to the detector.

Several classical methods also achieved high CPU throughput. Canny, KNN background subtraction, median-background differencing, and MOG2 processed 107.0815, 87.2614, 73.0763, and 71.9478 frames per second, respectively. Their accuracy varied widely, with median-background differencing providing a favorable balance between detection accuracy and CPU throughput in this benchmark. Such methods avoid neural-network training, although their parameters and box-construction rules still require calibration. They are relevant to fixed-camera recordings with consistent backgrounds and limited computing resources.

The measured GPU throughput of YOLOv8n slightly exceeded the acquisition rate of 60 frames per second, suggesting that detector inference could keep pace with acquisition under the benchmark conditions. Image transfer, tracking, and storage would add further processing time, so inference throughput alone does not establish real-time performance for a complete monitoring system.

Detection quality affects the subsequent reconstruction of trajectories and behavioral measurements [15-17]. False detections and missed mosquitoes can interrupt tracks even when the mean position error is small. Conversely, a lower multi-IoU score need not prevent useful movement analysis if centers are accurately located and detection errors are sufficiently rare. The combination of box metrics, centroid measures, and operating-point precision and recall provides a more useful assessment than any of these measures alone.

## 4.1. Scope and limitations

This study focused on adult *Aedes aegypti* mosquitoes recorded in a fixed cage and camera setup under controlled laboratory conditions. The performance of these methods in other mosquito species, backgrounds, camera systems, and mosquito densities remains to be evaluated. The known-count results are applicable when the number of visible mosquitoes matches the expected number, as occlusion or movement outside the camera's field of view may affect their usefulness. Finally, the reported results are based on frame-level detection and localization, and further evaluation is needed to determine how these methods perform when integrated into complete tracking and behavioral analysis systems.

## 4.2. Potential applications

The findings of this study have potential applications in mosquito behavioral research, automated monitoring, and vector surveillance. In laboratory experiments, accurate mosquito detection can support the analysis of flight activity, locomotion, movement trajectories, spatial distribution, and behavioral responses to experimental conditions. The choice of detection method will depend on the requirements of each application. YOLOv8n may be suitable when precise bounding-box localization and GPU processing are required, while median-background differencing and LoG offer alternatives for controlled recordings where mosquito positions are the main outcome. These methods could also support automated mosquito counting and provide an initial detection step for multi-object tracking systems. Beyond laboratory studies, computer vision has potential applications in camera-based mosquito surveillance, automated trapping systems, and insect population monitoring. VectorBrain has demonstrated the use of smartphone images for automated mosquito identification [21], highlighting another potential direction for image-based vector monitoring. However, applying the detection methods evaluated here to field surveillance, smart traps, or other insect species would require further testing under different environmental conditions and on the intended hardware. Overall, this benchmark provides a basis for selecting detection methods according to the accuracy, localization, and computational requirements of different applications.

# 5. Conclusion

This benchmark of 23 computer-vision methods showed that mosquito-detection performance varies with the evaluation criteria and requirements of the application. YOLOv8n achieved the highest mAP50–95 (0.8995), with a GPU throughput of 65.15 frames per second. Deep-learning methods generally provided more accurate bounding-box localization, particularly at stricter IoU thresholds. However, several classical methods achieved comparable detection performance at IoU = 0.50. Median-background differencing, for example, achieved an AP50 of 0.9884 and an operating-point F1-score of 0.9868. The low centroid localization errors achieved by several classical methods further suggest their potential for applications where estimating mosquito positions is more important than precisely determining bounding-box boundaries.

Providing the known count of five mosquitoes improved detection performance for several methods, with median-background differencing achieving an F1-score of 0.9903 compared with 0.9993 for the leading deep-learning methods. However, this improvement was not observed across all methods, highlighting the importance of evaluating detection with and without prior knowledge of mosquito count separately. Overall, the findings demonstrate that no single detection approach is necessarily the most suitable for every application. Selecting an appropriate method requires consideration of factors such as detection accuracy, localization requirements, available experimental information, and computational resources. These findings provide a basis for selecting computer-vision methods for automated mosquito monitoring and behavioral research.

## Supplementary materials

The supplementary materials include three supplementary figures (S1–S3) and five supplementary tables (S1–S5). The figures are provided in PDF format, and the tables are provided as CSV files with an accompanying document containing their captions. These materials provide additional details on model parameters, validation performance, detection accuracy, centroid localization, and computational performance. The supplementary materials are also available through the GitHub repository.

## Acknowledgements

The authors acknowledge the capabilities of the CSIRO Australian Centre for Disease Preparedness (grid.413322.5) in undertaking this research, including infrastructure by the National Collaborative Research Infrastructure Strategy (NCRIS).

## Animal ethics statement

The experiments for chicken blood collection were conducted under animal ethics guidelines with approval from ACDP Animal Ethics Committee (#ACDP22010).

## Data availability

The data supporting the findings of this study may be made available by the corresponding author upon reasonable request, subject to applicable institutional approvals and data-sharing restrictions.

## Code and model availability

The benchmarking code, hyperparameter configurations, and supplementary results are available at https://github.com/Nouman-AI/MosquitoDetectionBenchmark. The trained checkpoints for the ten deep-learning models are archived on Zenodo at https://doi.org/10.5281/zenodo.24021658. The GitHub repository provides portable reference implementations of the benchmark methods and associated evaluation procedures.

## Funding

The study was partly funded by CSIRO, which provided strategic funding to P.N.P. and N.J. The funders had no role in study design, data collection and analysis, decision to publish, or manuscript preparation.

## Competing interests

The authors declare that they have no known competing financial interests or personal relationships that could have appeared to influence the work reported in this paper.